\documentclass[11pt,letterpaper]{article}

\usepackage[T1]{fontenc}
\usepackage{times}
\usepackage[margin=1.05in,top=0.95in,bottom=1in,footskip=0.5in]{geometry}
\usepackage{amsmath,amssymb}
\usepackage{graphicx}
\usepackage{booktabs}
\usepackage{microtype}
\usepackage{caption}
\usepackage[authoryear,round]{natbib}
\usepackage{xcolor}
\definecolor{linkblue}{HTML}{14526B}
\usepackage[colorlinks=true,allcolors=linkblue]{hyperref}
\title{\vspace{-1.5em}\bfseries
  Local Calibration Is Not Enough:\\[3pt]
  Coherent Spatial Dependence for Query-Level Uncertainty}

\newcommand{\AuthorNames}{Onkar Jadhav, Tim French, Matthew Rayson, and Nicole L. Jones}

\author{
    Onkar Jadhav\thanks{Corresponding author.
    Email: \texttt{onkara.jadhav1993@gmail.com}},
    Tim French, Matthew Rayson, and Nicole L. Jones
    \\[6pt]
    \small The University of Western Australia, Perth, Australia
}

\date{}

\hypersetup{
    pdftitle={Local Calibration Is Not Enough: Coherent Spatial Dependence for Query-Level Uncertainty},
    pdfauthor={\AuthorNames}
}

\begin{document}
\maketitle
\vspace{-1.65em}

\begin{abstract}
Probabilistic models for spatial fields can appear well calibrated locally while giving unreliable uncertainty for downstream spatial queries. We study what is lost when local predictive uncertainty is preserved but cross-region dependence is discarded. For linear queries, we derive the exact factorization
$R_w=N_{\mathrm{eff}}(w)\kappa(w)$,
separating effective spatial participation from cross-region coherence.
On Western Australian sea-surface temperature, removing cross-patch sample correspondence reduces nominal-$90\%$ domain-mean coverage from $89.5\%$ to $20.4\%$ and underestimates its variance by a factor of $46.65$. A leading coherent mode explains only $9.99\%$ of total field variance but $99.7\%$ of domain-mean variance; removing it changes $R$ from $46.65$ to $0.14$. The effect is also present in stochastic PDE reference distributions and is reproduced by two distinct generative architectures. These results motivate preserving coherent
large-scale structure alongside local uncertainty.
Using three modes estimated on 2010, a
local-plus-low-rank correction achieves median
variance recovery of $99.4\%$ for positive
aggregates and $98.7\%$ for contrasts across
500 spatial queries on held-out 2011 data.
\end{abstract}

\section{Introduction}
\label{sec:introduction}

Generative models are increasingly used to represent uncertainty in high-dimensional spatial systems, from global weather forecasting and regional downscaling to stochastic surrogate models for partial differential equations \citep{li2024seeds,andrae2025continuous,price2025gencast,mardani2025corrdiff,park2026dll,kovachki2023neural}. Their value is not simply that they produce multiple plausible fields. A predictive distribution can be propagated to quantities used downstream, including regional averages, spatial contrasts, threshold-exceedance areas, maxima, and integrated physical quantities. For spatial aggregates and, more generally, multivariate functionals, uncertainty depends not only on the distribution at each location but also on how fluctuations across the field occur together. Here we focus on linear spatial functionals, for which this dependence can be characterized exactly.

This distinction is well recognized in probabilistic forecasting. Proper scoring rules provide a principled basis for assessing predictive distributions \citep{gneiting2007strictly}, while multivariate scores and spatial diagnostics were developed precisely because univariate verification does not characterize dependence \citep{scheuerer2015variogram,jacobson2020beyond,allen2024calibration}. Aggregation and transformation can further target application-specific properties of multivariate forecasts \citep{pic2025aggregation}, while the Schaake shuffle and ensemble copula coupling explicitly reconstruct spatial or temporal dependence after marginal post-processing \citep{clark2004schaake,schefzik2013ecc}.
Classical change-of-support and design-effect theory likewise link aggregate
variance to spatial dependence and support \citep{gotway2002combining,
chiles2012geostatistics,kish1965survey}. Here we hold the query and block
marginals fixed and isolate the distortion from deleting cross-block posterior dependence.

Modern generative forecasting systems confront the same issue: GenCast, for example, evaluates spatially aggregated quantities, cyclone tracks, and regional wind power because these depend on the joint forecast distribution \citep{price2025gencast}. Probabilistic neural operators also target uncertainty over function-valued outputs \citep{bulte2025pno}. Our question is narrower and mechanistic: when cross-region dependence is approximated, which spatial covariance structures determine the resulting downstream uncertainty error?

The less understood problem is what information is lost when that dependence is represented only approximately. For scalability, parallelism, storage, or domain decomposition, uncertainty may instead be generated or retained locally over tiles or spatial blocks, preserving local distributions while representing cross-region dependence separately or not at all. Local samples or marginal summaries may also be retained without global realization identity. These representations need not destroy dependence if an explicit coupling mechanism restores it, but local uncertainty alone does not encode which fluctuations occur together across the domain. A spatial ensemble is therefore more than a collection of local distributions: correspondence between its members across space is itself part of the predictive information.

Our block-independent construction isolates this information. We use block independence as a controlled dependence intervention rather than as a proposed inference procedure. We preserve the empirical distribution within every block and remove only cross-block sample correspondence. It is therefore the sample-based analogue of replacing the joint distribution by the product of its block marginals. In a structured patchwise generative model, this corresponds to the distinction between drawing one globally paired latent realization whose patch coefficients remain associated across the domain and drawing each patch independently from its learned marginal coefficient distribution. The intervention asks a controlled question: what downstream uncertainty is lost when local uncertainty is retained but global coupling is not?

For a linear spatial query $F_w(u)=w^\top u$, where $u\in\mathbb{R}^d$ is the predicted field and $w\in\mathbb{R}^d$ specifies the spatial weights, its variance depends on the joint covariance $\Sigma_u=\mathrm{Cov}(u)$ through $\mathrm{Var}[F_w(u)]=w^\top\Sigma_u w$. Two representations can therefore agree on every marginal variance while assigning substantially different uncertainty to $F_w$. More importantly, the magnitude and even the direction of that disagreement depend on the geometry of $w$. Existing diagnostics can reveal misspecified dependence, and post-processing can attempt to reconstruct it, but they do not by themselves explain why one downstream query is severely affected while another, involving much of the same domain, is not. This is the problem we study.

We first examine PatchPODiff, a structured diffusion model that jointly samples patchwise proper orthogonal decomposition (POD) coefficients for sea-surface temperature (SST) over Western Australia. For the domain mean, the retained joint ensemble gives $89.5\%$ coverage for a nominal $90\%$ interval, whereas the block-independent representation gives only $20.4\%$ coverage and underestimates functional variance by a factor of $R=46.65$. Yet spatial extent alone does not explain the error. Broad positive averages and broad sign-changing contrasts involve many of the same regions but exhibit very different amplification. We show that the full-to-block variance ratio admits the exact factorization $R_w=N_{\mathrm{eff}}(w)\kappa(w)$, where $N_{\mathrm{eff}}$ measures the effective participation of uncertain block contributions and $\kappa$ measures their coherence in the joint ensemble. Participation bounds the potential amplification; coherence determines how much is realized.

For SST, the mechanism is strikingly low dimensional. A coherent mode is a large-scale spatial pattern associated with an eigenvector of the predictive
covariance. The leading coherent mode explains only $9.99\%$ of total field variance, yet accounts for $99.7\%$ of the variance of the domain mean. Removing this mode changes $R$ from $46.65$ to $0.14$, reversing the direction of the block-independence error. Different coherent modes dominate north--south and east--west contrasts. These interventions expose the mechanism directly: query geometry selects coherent modes, which determine coherence and hence the resulting functional uncertainty error. Field-space variance explained is therefore a poor proxy for functional importance.

Simple corrections do not remove this query dependence. Post-hoc rescaling transfers poorly across queries and years, while local Mat\'ern covariance misses persistent long-range correlation. Adding a common component helps broad positive aggregates but not sign-changing contrasts, motivating local dependence augmented by coherent large-scale components when retaining the full joint ensemble is impractical \citep{cressie2008frk,banerjee2008gaussian}. We evaluate this local-plus-low-rank representation in Section~\ref{sec:lowrank_correction}.

Finally, the effect is not specific to SST or PatchPODiff. It appears directly in a stochastic advection-diffusion reference distribution and is reproduced by PatchPODiff. In stochastic Darcy flow, Diffusion Last Layer \citep{park2026dll} similarly tracks the query-dependent amplification of an empirical PDE reference. The magnitude varies across systems, but the phenomenon is not architecture specific.

Our contributions are:
(i) we formalize block independence as a controlled intervention that preserves local uncertainty while removing cross-region sample correspondence, and derive the exact decomposition $R_w=N_{\mathrm{eff}}(w)\kappa(w)$ with $R_w\leq N_{\mathrm{eff}}(w)$;
(ii) we show across designed and random spatial queries that participation alone does not determine functional uncertainty error, because query geometry controls coherence;
(iii) we identify and intervene on the coherent modes underlying this behavior, showing that modes explaining modest field-space variance can dominate particular downstream quantities;
and (iv) we demonstrate the effect directly in stochastic PDE reference distributions and across two generative architectures, and evaluate a local-plus-low-rank correction against calibration and covariance baselines on held-out queries.
\section{From Joint Fields to Query-Level Uncertainty}
\label{sec:theory}

\subsection{Predictive distribution and downstream queries}
\label{sec:queries}

Let $u\in\mathbb{R}^d$ denote a spatial field with predictive samples $\{u^{(m)}\}_{m=1}^{M}$. We consider downstream linear queries $F_w(u)=w^\top u$, where $w\in\mathbb{R}^d$ specifies how locations contribute to the quantity of interest. Positive weights represent regional or domain averages, sign-changing weights define spatial contrasts, and compact weights describe local averages. Thus, $w$ is not merely a readout vector. It defines the geometry through which the predictive distribution is observed.
\begin{table}[htbp]
\centering
\caption{Notation used in the dependence analysis.}
\label{tab:notation}
\small
\setlength{\tabcolsep}{6pt}
\begin{tabular}{ll}
\toprule
Symbol & Meaning \\
\midrule
$u,w,F_w$ & Field, weights, linear query $w^\top u$ \\
$M,P$ & Ensemble members, spatial blocks \\
$U_c,A_c$ & Centered field and latent samples \\
$b,D,a$ & Affine decoder offset, matrix, coefficients \\
$q=D^\top w$ & Latent query weights \\
$V_{\rm full},V_{\rm block}$ & Joint, block-independent variance \\
$R_w$ & $V_{\rm full}/V_{\rm block}$ \\
$N_{\rm eff},\kappa$ & Participation, coherence \\
$\lambda_j,g_j$ & Latent covariance eigenpairs \\
\bottomrule
\end{tabular}
\end{table}

To isolate the role of cross-region dependence, we partition the field into $P$ non-overlapping spatial blocks. The joint ensemble retains the original correspondence between blocks within each predictive sample. The block-independent ensemble preserves the empirical distribution within every block while removing cross-block sample correspondence. This construction is not proposed as an inference procedure. It is the sample-based analogue of replacing the joint distribution by the product of its block marginals, and isolates the information lost whenever local uncertainty is retained without an explicit mechanism for global coupling. The intervention therefore changes dependence only; the predictive model and all blockwise samples remain unchanged.

We quantify its effect for query $w$ by
$R_w=V_{\mathrm{full}}(w)/V_{\mathrm{block}}(w)$.
Here, $R_w>1$ indicates that block independence underestimates query variance, $R_w<1$ indicates overestimation, and $R_w=1$ indicates no change.

\subsection{Sample-space and structured latent evaluation}
\label{sec:latent_variance}
The dependence analysis is model independent. Let $U_c\in\mathbb{R}^{M\times d}$ contain predictive samples centered by their ensemble mean, with rows corresponding to realizations. Partition $U_c=[U_{c,1},\ldots,U_{c,P}]$ consistently with $w$, and define $v_p=U_{c,p}w_p$.
For the product of the empirical block marginals,
\begin{equation}
    V_{\mathrm{full}}(w)
    =
    \frac{1}{M-1}
    \left\|\sum_{p=1}^{P}v_p\right\|_2^2,
    \qquad
    V_{\mathrm{block}}(w)
    =
    \frac{1}{M-1}\sum_{p=1}^{P}\|v_p\|_2^2.
    \label{eq:sample_variance}
\end{equation}
Thus, block independence preserves each block's contribution magnitude but removes whether contributions reinforce or cancel across samples.

For an affine structured model $u=b+Da$, where
$b$ is the reconstruction offset, $D$ the fixed
decoder and $a$ the latent coefficient vector,
the same quantities can be evaluated directly
in latent space. Let $A_c\in\mathbb{R}^{M\times PK}$
contain the centered latent samples, with $K$
coefficients per patch. With $q=D^\top w$,
\[
    F_w(u)=w^\top b+q^\top a,
    \qquad
    V_{\mathrm{full}}(w)=\frac{\|A_cq\|_2^2}{M-1},
\]
with $v_p=A_{c,p}q_p$ under the corresponding latent partition. This avoids dense covariance construction and full-resolution decoding; repeated-query timing is reported in Appendix~\ref{app:query_timing}.

\subsection{Participation and coherence}
\label{sec:participation_coherence}

Equation~\ref{eq:sample_variance} separates two properties of the query. Defining
$s_p=\|v_p\|_2/\sqrt{M-1}$, we introduce effective participation and coherence as
\begin{equation}
    N_{\mathrm{eff}}(w)
    =
    \frac{
        \left(\sum_p s_p\right)^2
    }{
        \sum_p s_p^2
    },
    \qquad
    \kappa(w)
    =
    \frac{
        \left\|\sum_p v_p\right\|_2^2
    }{
        \left(\sum_p\|v_p\|_2\right)^2
    }.
    \label{eq:participation_coherence}
\end{equation}
$N_{\mathrm{eff}}$ measures how broadly uncertainty is distributed across the spatial partition, while $\kappa$ measures whether those contributions reinforce or cancel in the retained joint ensemble.

Combining these quantities gives the exact factorization
\begin{equation}
    \boxed{
        R_w
        =
        N_{\mathrm{eff}}(w)\kappa(w)
    },
    \qquad
    0\leq\kappa(w)\leq1,
    \qquad
    R_w\leq N_{\mathrm{eff}}(w).
    \label{eq:factorization}
\end{equation}
Thus, $R_w$ can be viewed as a query-specific design-effect analogue, with the query fixed and only cross-block posterior dependence removed.
Participation therefore bounds the potential amplification caused by removing cross-block dependence, but does not determine the amplification that is realized. The latter depends on coherence, which requires the joint ensemble.

\begin{figure}[tbp]
    \centering
    \includegraphics[width=\linewidth]{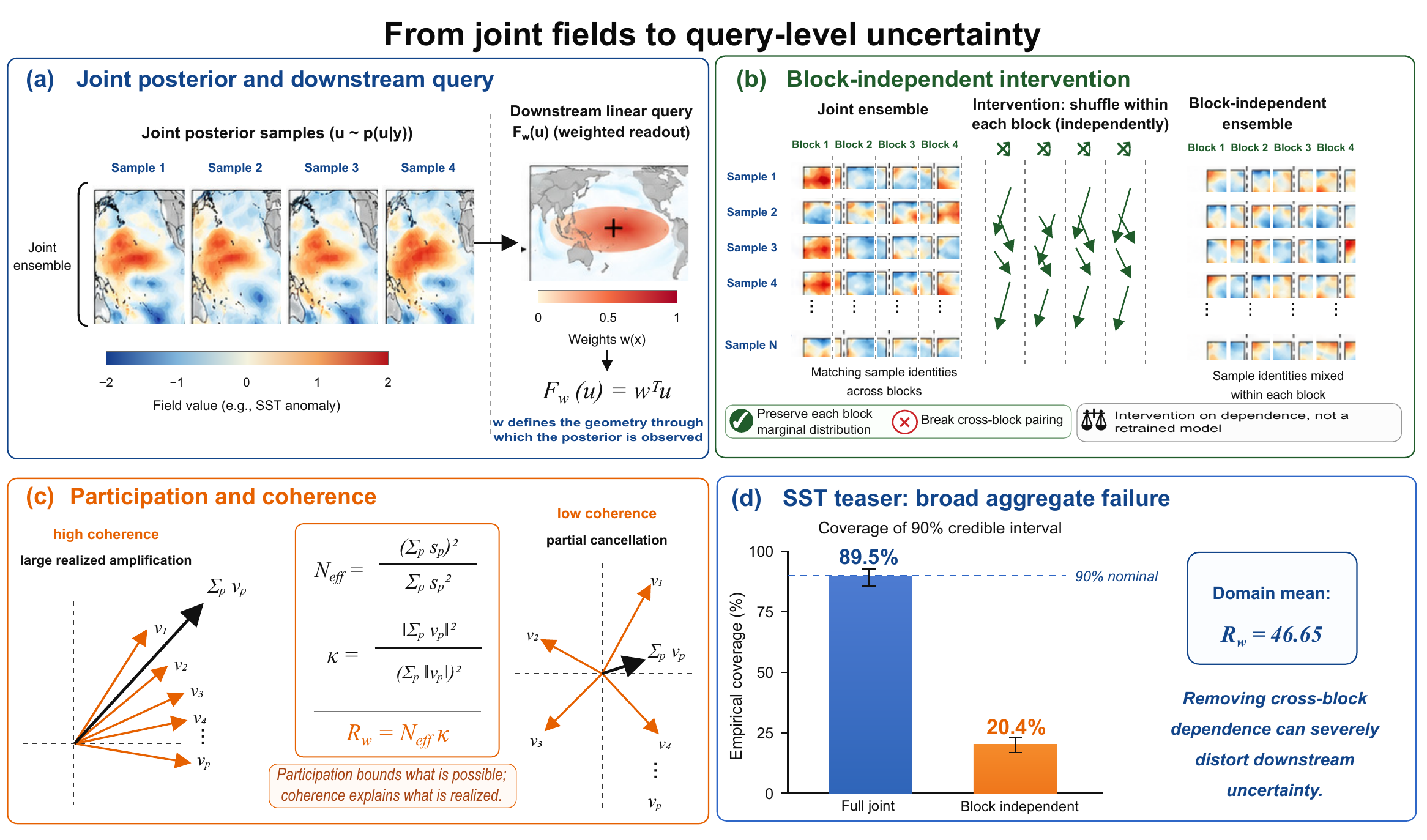}
    \caption{\textbf{From joint fields to query-level uncertainty.}
    \textbf{(a)} Joint posterior and spatial query $F_w$.
    \textbf{(b)} Block independence preserves local uncertainty while removing cross-block correspondence.
    \textbf{(c)} Alignment or cancellation of block contributions motivates $N_{\mathrm{eff}}$ and $\kappa$.
    \textbf{(d)} SST domain-mean example: $R_w=46.65$ and nominal-$90\%$ coverage drops from $89.5\%$ to $20.4\%$.}
    \label{fig:query_geometry_concept}
\end{figure}

This distinction makes the role of query geometry explicit. For a regional mean, same-sign weights allow coherent large-scale fluctuations to reinforce across the queried region. For a spatial contrast, sign-changing weights can make the same fluctuation cancel after projection onto the query. Two queries may therefore have similar $N_{\mathrm{eff}}$ but very different $\kappa$, and consequently very different $R_w$. Figure~\ref{fig:query_geometry_concept} summarizes the dependence intervention and its effect on query-level uncertainty. Section~\ref{sec:results_geometry} tests this prediction across designed and randomly generated spatial queries.

\section{Experimental Setting}

We study three systems. Our primary SST experiment uses PatchPODiff \citep{jadhav2026podifflatentdiffusionproper,patchPODiff} over the Western Australian coastal domain and evaluates a held-out 2011 predictive ensemble using domain, north, south, N--S, and E--W queries. PatchPODiff is conditioned on coarse ACCESS-S2
SST fields regridded to the $640\times480$
Regional Ocean Modeling System (ROMS) grid,
with high-resolution SST anomalies as the target.
SST query intervals use the day-wise Gaussian
approximation $\mu_{w,t}\pm1.6449\sqrt{V_{w,t}}$.
We compute $R_w$, $N_{\mathrm{eff}}$ and $\kappa$
on each day before averaging over 2011, while
coverage is evaluated over the 363 test days.
A controlled stochastic advection--diffusion system provides direct conditional PDE samples against which PatchPODiff can be compared. Finally, stochastic Darcy flow provides a second reference distribution and Diffusion Last Layer (DLL) supplies an independent probabilistic architecture. Dataset, architecture, training, partition, sampling, and query details are provided in Appendix~\ref{app:experimental_details}.

\section{Query Geometry Controls Functional Uncertainty Error}
\label{sec:query_geometry_results}

\subsection{Local uncertainty does not determine uncertainty of spatial aggregates}
\label{sec:results_canonical}
\begin{figure}[tbp]
    \centering
    \includegraphics[width=\linewidth]{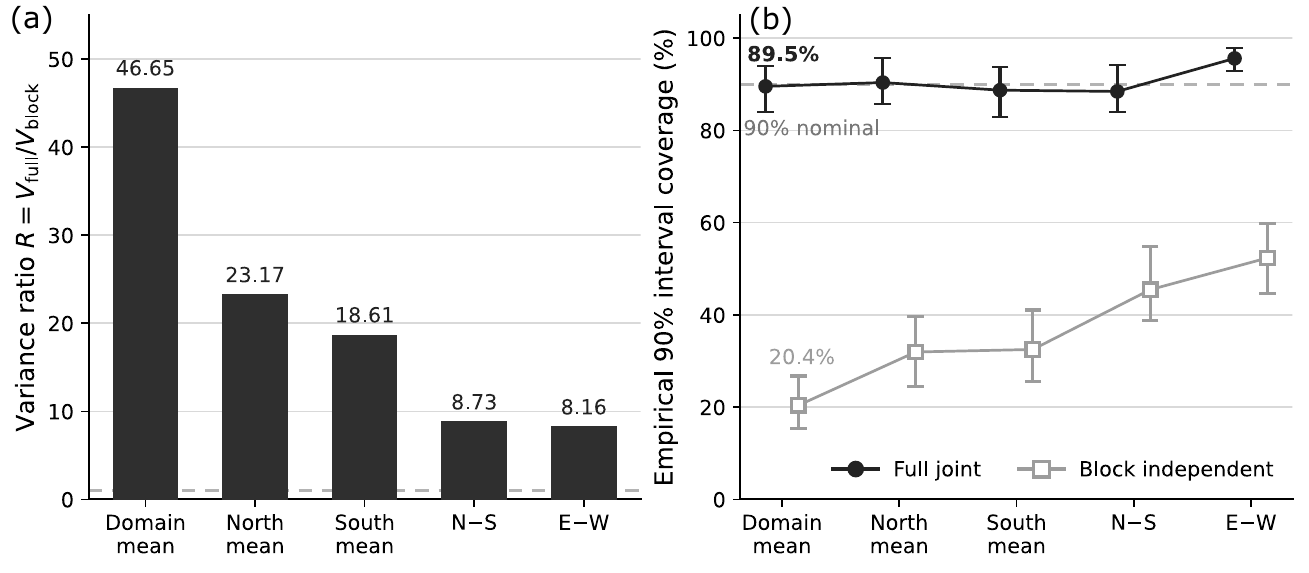}
    \caption{\textbf{Effect of removing cross-block dependence on canonical SST queries.}
    \textbf{(a)} Functional variance ratio $R=V_{\mathrm{full}}/V_{\mathrm{block}}$; the dashed line marks $R=1$.
    \textbf{(b)} Empirical coverage of nominal $90\%$ intervals. Error bars show $95\%$ confidence intervals from a 14-day moving-block bootstrap with 5000 replicates.}
    \label{fig:canonical_sst_uq}
\end{figure}
The SST predictive ensemble is reasonably well behaved marginally: PatchPODiff attains an RMSE of $0.414$, a CRPS of $0.223$, and $86.8\%$ coverage for nominal $90\%$ intervals, increasing to $87.7\%$ after marginal calibration. Additional marginal metrics are reported in Appendix~\ref{app:marginal_uq}.

This local calibration does not carry over to spatial aggregates. For the domain mean, the retained joint ensemble gives $89.5\%$ coverage, while removing cross-block dependence reduces it to $20.4\%$ and yields $R=46.65$ (Figure~\ref{fig:canonical_sst_uq}). The effect remains large but varies across queries: $R$ ranges from $18.61$--$23.17$ for the north and south means and from $8.16$--$8.73$ for the two spatial contrasts. The joint ensemble remains near nominal across all five queries, whereas block independence substantially undercovers. The moving-block bootstrap intervals in Figure~\ref{fig:canonical_sst_uq} and Table~\ref{tab:block_bootstrap} show that this separation is robust to temporal dependence. A 14-day moving-block bootstrap gives non-overlapping $95\%$ intervals for joint and block-independent coverage, including $84.02$--$93.94\%$ versus $15.43$--$26.73\%$ for the domain mean. The effect also persists under season-matched evaluation and ensemble-size reduction, with domain $R=44.41$ already at $M=25$ versus $46.65$ at $M=100$; full robustness results are in Appendix~\ref{app:robustness}.

The result also depends on partition size:
merging the 300 patches into 50, 25, 12, 6
and 2 blocks reduces domain-mean $R$ to
$18.7$, $11.3$, $6.8$, $3.9$ and $1.74$,
respectively. Pixelwise independence instead gives
$R\approx9{,}879$. For the two-block partition,
the north--south contrast gives $R=0.48$,
showing that the error can also reverse sign.

\subsection{Participation is not enough}
\label{sec:results_geometry}

The decomposition in Section~\ref{sec:participation_coherence} explains why broad queries need not fail equally.
For the domain mean, the mean daily values are
$N_{\mathrm{eff}}=266.98$, $\kappa=0.174$, and $R=46.65$.
By comparison, the north-minus-south and east-minus-west contrasts still have broad
participation, with mean $N_{\mathrm{eff}}=186.44$ and $187.04$, but much lower
coherence, $\kappa=0.047$ and $0.043$, with mean $R=8.73$ and $8.16$.
Thus, spatial participation sets the opportunity for amplification, but coherence
determines how strongly it is realized.

A support-size sweep shows the complementary trend. Positive averages over $3\times3$ patches give $R\approx4.0$--$4.9$, increasing to $R\approx7.5$--$9.5$ for $5\times5$ supports and $R=46.65$ for the full-domain mean. Broader support increases the potential effect of discarded dependence, but does not determine its magnitude.

\subsection{Random queries confirm the geometry effect}
\label{sec:random_queries}

We next test 500 smooth random spatial queries, split equally between non-negative aggregates and zero-mean contrasts. Both families participate broadly, with median $N_{\mathrm{eff}}=218.8$ and $187.8$, respectively, but their coherence differs sharply: median $\kappa=0.180$ for positive queries and $0.0395$ for contrasts. Consequently, median $R$ falls from $38.81$ to $7.44$.
The coverage results show the same separation. Joint-ensemble coverage remains close to nominal for both families, at $88.9\%$ and $91.9\%$, while block-independent coverage falls to $22.2\%$ for positive queries and $55.2\%$ for contrasts. Across correlation length scales, contrast queries increase from roughly $R=4.0$ to $8.6$, yet remain far less coherent than positive aggregates. Query sign structure therefore changes coherence much more strongly than participation.

\section{Coherent Predictive Covariance Modes Explain the Error}
\label{sec:coherent_modes}

\subsection{A mode can be small globally and dominant for one query}
\label{sec:mode_importance}
\begin{figure}[tbp]
    \centering
    \includegraphics[width=\linewidth]{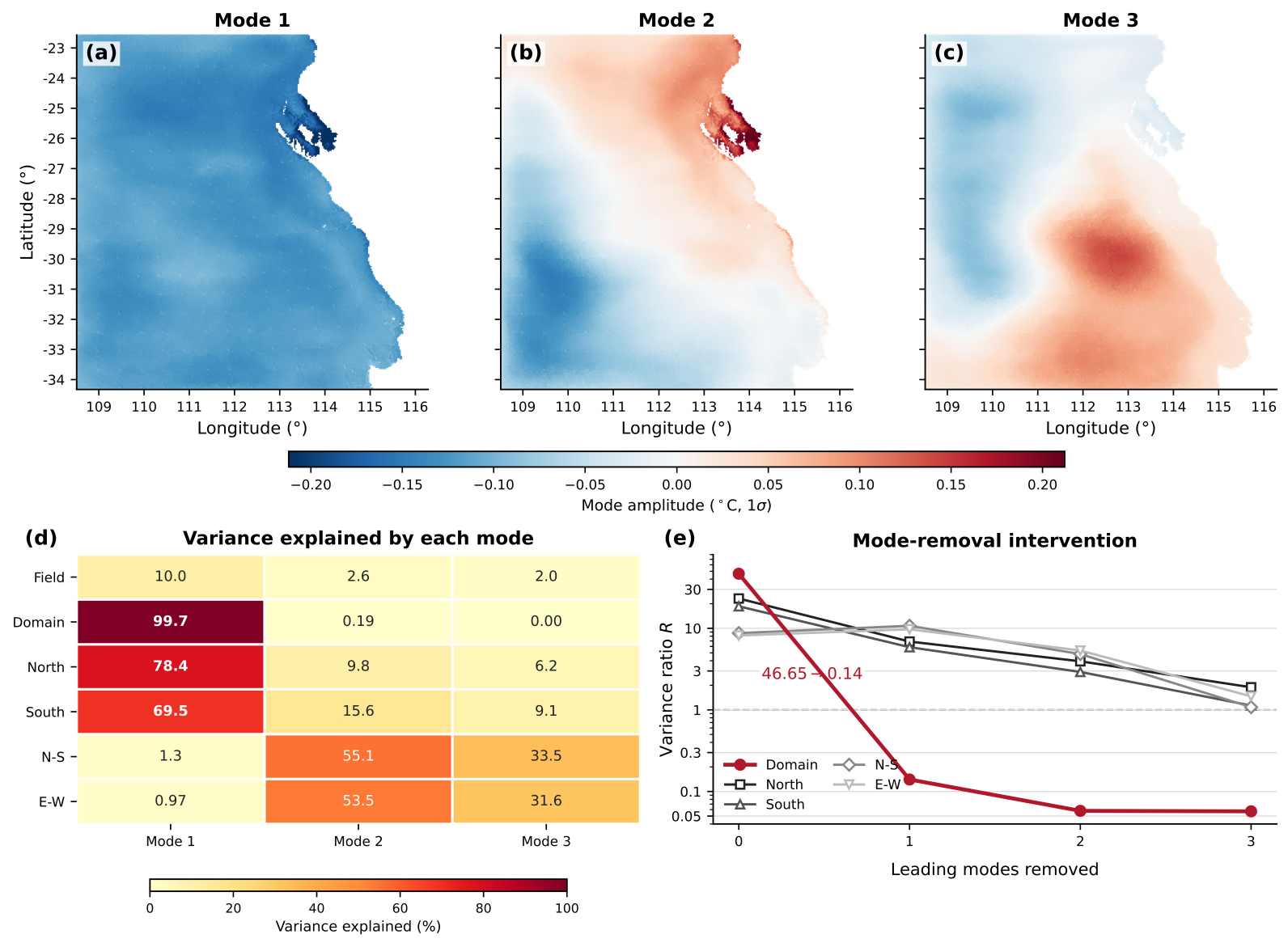}
    \caption{\textbf{Coherent modes explain query-dependent amplification.}
\textbf{(a--c)} leading predictive covariance modes learned on 2010.
\textbf{(d)} Their field- and query-level variance contributions.
\textbf{(e)} Variance ratio after successive mode removal on 2011.}
    \label{fig:coherent_modes}
\end{figure}

To identify the structures behind the query-dependent amplification, we compute eigenmodes $g_j\in\mathbb{R}^{8700}$ of the empirical latent covariance from the 2010 predictive ensemble, freeze them, and evaluate them on 2011.
Posterior samples are centered separately
within each 2010 calibration day before
pooling the covariance. Both eigenvectors
and eigenvalues are frozen; the modal
variance fractions in Table~\ref{tab:mode_contributions}
are computed from 2010, while the
mode-removal results use 2011.
Figure~\ref{fig:coherent_modes}a--c visualizes the corresponding decoded field patterns $Dg_j$. Their importance depends strongly on the query. Mode 1 explains only $9.99\%$ of total field variance, but $99.70\%$ of the variance of the domain mean. Its contribution is also large for the north and south means, at $78.36\%$ and $69.53\%$, but falls to only $1.34\%$ for north-minus-south and $0.97\%$ for east-minus-west. Field-space variance explained is therefore a poor proxy for query importance.

\subsection{Different query geometries select different modes}
\label{sec:mode_geometry}

The spatial structure of the leading modes explains this difference. Mode 1 is coherent and predominantly same-sign across the domain, making it naturally aligned with positive spatial averages. Modes 2 and 3 contain large-scale sign changes and contribute much more strongly to spatial contrasts. Together, modes 2 and 3 explain $55.1\%$ and $33.5\%$ of the north-minus-south variance, and $53.5\%$ and $31.6\%$ of the east-minus-west variance. Different queries therefore extract different coherent structures from the same predictive ensemble. This gives the mechanistic chain
\begin{equation}
    \text{query geometry}
    \rightarrow
    \text{mode alignment}
    \rightarrow
    \kappa
    \rightarrow
    R.
    \label{eq:mode_mechanism}
\end{equation}
The participation of a query determines how broadly it draws uncertainty from the domain, while its alignment with these coherent modes determines whether those contributions reinforce or cancel.

\subsection{Mode removal reveals the mechanism}
\label{sec:mode_intervention}

We test this interpretation directly by removing the frozen modes before recomputing $R$ on 2011. For the domain mean, removing Mode 1 changes $R$ from $46.65$ to $0.14$ (Figure~\ref{fig:coherent_modes}e). Block independence initially underestimates the domain-mean variance by a factor of $46.65$, but after the dominant coherent mode is removed it overestimates the remaining variance by approximately $1/0.14\approx7.1$. The omitted cross-region contribution is therefore neither universally positive nor recoverable by a one-sided variance inflation.
The contrast queries respond differently. Removing Mode 1 increases north-minus-south from $R=8.73$ to $10.74$ and east-minus-west from $8.16$ to $9.73$, confirming that this mode is not their main source of amplification. After removing Modes 1--3, the corresponding ratios fall to $1.08$ and $1.47$; the south and north means reach $1.13$ and $1.89$, respectively. The ratios do not all return exactly to one, so residual dependence remains. Nevertheless, most of the large query-dependent amplification is associated with only a few coherent modes. Exact mode contributions and mode-removal ratios are reported in
Appendix~\ref{app:mode_details}.

\section{Recovery and generality of query-level uncertainty}
\label{sec:alternatives}

The preceding analysis identifies coherent cross-region structure as the main source of query-level error. We next compare post-hoc and dependence-aware corrections, then test the phenomenon in independent stochastic PDE settings.

\subsection{Post-hoc corrections remain query dependent}
\label{sec:rescaling}

A natural alternative is to retain independent blocks and recalibrate the resulting functional uncertainty. We fit a global scale and separate query-specific scales on 2010, then evaluate them without refitting on 2011. Table~\ref{tab:recalibration} shows that both improve coverage, but neither recovers the joint predictive distribution. For the domain mean, coverage rises from $20.4\%$ under block independence to $55.4\%$ with a global scale and $66.7\%$ with a query-specific scale, compared with $89.5\%$ for the retained joint ensemble.

\begin{table}[htbp]
\caption{\textbf{Nominal-$90\%$ functional coverage on 2011.}
Scaling and conformal corrections are fitted on 2010; ECC uses a 2010 dependence template.}
\label{tab:recalibration}
\centering
\small
\setlength{\tabcolsep}{6pt}
\begin{tabular}{lcccccc}
\toprule
Query & Block & Global & Q-spec. & Conf. & ECC & Joint \\
\midrule
Domain & 20.4 & 55.4 & 66.7 & 73.6 & 73.0 & 89.5 \\
North  & 32.0 & 75.5 & 79.9 & 85.4 & 81.0 & 90.4 \\
South  & 32.5 & 77.4 & 74.9 & 78.8 & 70.0 & 88.7 \\
N-S    & 45.5 & 90.9 & 82.1 & 82.9 & 68.0 & 88.4 \\
E-W    & 52.3 & 97.8 & 90.4 & 88.2 & 77.0 & 95.6 \\
\bottomrule
\end{tabular}
\end{table}
The fitted scales also transfer poorly across queries. The east-minus-west scale gives $90.4\%$ coverage for that contrast but only $41.6\%$ for the domain mean, while the domain-mean scale raises east-minus-west coverage to $99.7\%$. The domain scale also drifts from $4.44$ in 2010 to an oracle value of approximately $7.25$ in 2011.

Functional conformal calibration improves coverage relative to block independence but remains
query specific. A historical-template copula reordering
(ECC-style) baseline uses nearest-calendar-day
2010 ensemble templates to restore sample
dependence and improve coverage, but remains at
68.0\%--81.0\% across the five queries.
Its mean absolute coverage gap from the retained joint ensemble is 16.7 percentage points,
versus 2.3 points for the rank-3 coherent correction in Section~\ref{sec:lowrank_correction}. Thus, dependence
reconstruction helps, but a fixed historical template does not fully recover query-level
uncertainty.

A summary of coverage gaps and interval scores,
including rank-three and residual-EOF corrections,
is reported in Appendix~\ref{app:extended_baselines}.

\subsection{A few coherent modes recover query-level uncertainty}
\label{sec:lowrank_correction}

We next test whether the missing dependence can be recovered with a small number of coherent modes estimated on 2010. Starting from the block-independent variance, we add only the cross-block contribution of the first $r$ frozen modes,
\begin{equation}
    V_r(w)
    =
    V_{\mathrm{block}}(w)
    +
    \sum_{j=1}^{r}\lambda_j
    \left[
        (g_j^\top q_w)^2
        -
        \sum_{p=1}^{P}(g_{j,p}^\top q_{w,p})^2
    \right],
    \label{eq:lowrank_crossblock}
\end{equation}
where $q_w=D^\top w$. The subtraction avoids double-counting within-block variance already contained in $V_{\mathrm{block}}$. Let $C_{p,t}$ be the current covariance of
block $p$, $G_r=[g_1,\ldots,g_r]$,
$\Lambda_r=\operatorname{diag}(\lambda_1,\ldots,\lambda_r)$,
and $L_p$ the rows of $L=G_r\Lambda_r^{1/2}$
corresponding to block $p$.
The covariance associated with
Equation~\ref{eq:lowrank_crossblock} is
positive semidefinite whenever
$C_{p,t}\succeq L_pL_p^\top$ for every block.
This condition holds for all 108,900 SST
day--block pairs; a general PSD-safe extension
is given in Appendix~\ref{app:psd_correction}. For coverage, $V_{\mathrm{block}}$ is replaced by $V_r$ in the same
day-wise interval construction used in Appendix~\ref{app:sst_details}.
\begin{figure}[tbp]
    \centering
    \includegraphics[width=\linewidth]{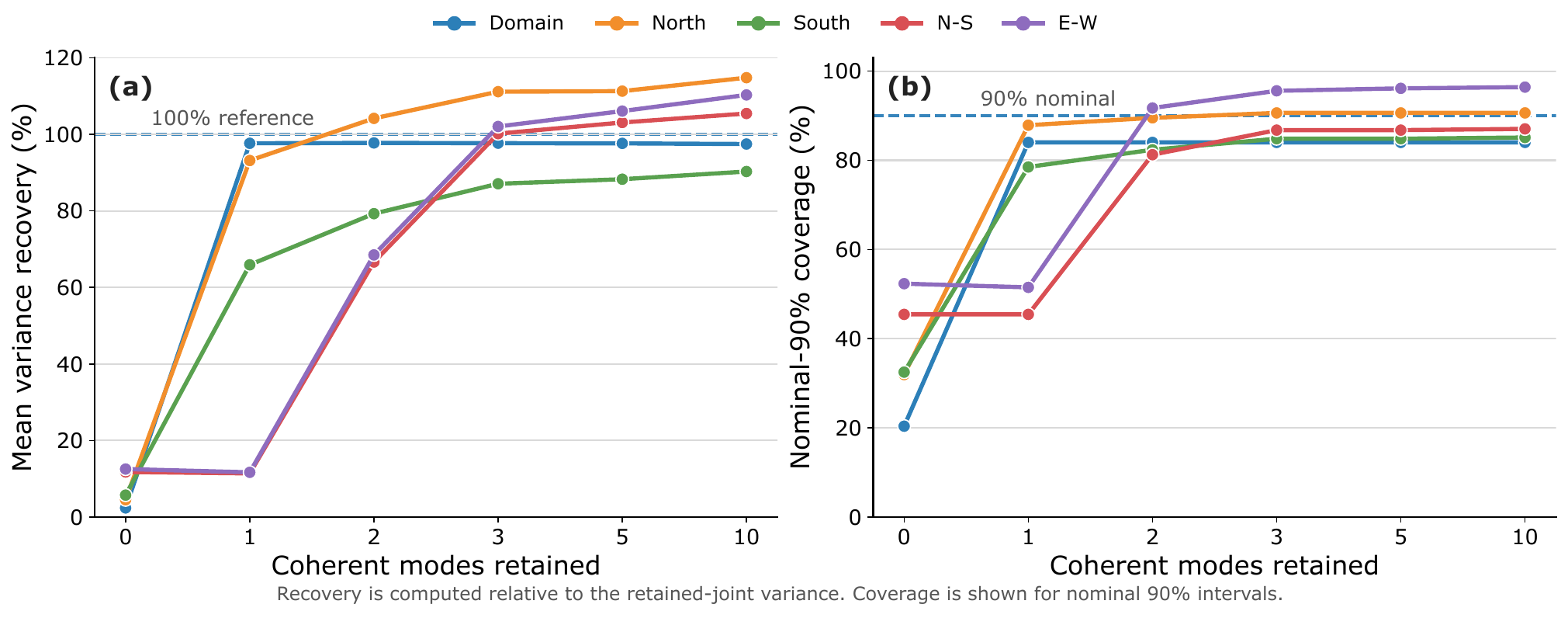}
    \caption{\textbf{A few coherent modes recover query-level uncertainty.}
    \textbf{(a)} Mean functional variance recovery after restoring the cross-block covariance carried by the first $r$ frozen modes.
    \textbf{(b)} Corresponding nominal-$90\%$ coverage on 2011. A single mode restores the domain mean, while three modes recover the five query variances to $87.1\%$--$111.1\%$ of the retained-joint values.}
    \label{fig:lowrank_recovery}
\end{figure}
Recovery is strongly query dependent (Figure~\ref{fig:lowrank_recovery}). One mode raises domain-mean variance recovery from $2.4\%$ to $97.7\%$, but leaves north--south and east--west at only $11.4\%$ and $11.7\%$. With three modes, recovery reaches $97.7\%$, $111.1\%$, $87.1\%$, $100.2\%$, and $102.0\%$ for the domain, north, south, north--south, and east--west queries, respectively. Higher ranks provide little additional benefit. Nominal-$90\%$ coverage at rank three is $84.0\%$, $90.6\%$, $84.8\%$, $86.8\%$, and $95.6\%$, close to the retained-joint values of $89.5\%$, $90.4\%$, $88.7\%$, $88.4\%$, and $95.6\%$.

The rank-three correction also generalizes
to the 500 random queries in
Section~\ref{sec:random_queries}, recovering
median variances of $99.4\%$ for positive
aggregates and $98.7\%$ for zero-mean
contrasts. Corresponding nominal-$90\%$
coverages are $88.8\%$ and $91.7\%$
(Appendix~\ref{app:random_rank_recovery}).
Modes estimated from 2010 forecast residuals,
without historical joint predictive samples,
give a mean absolute coverage gap of $2.1$
percentage points from the joint ensemble,
compared with $2.3$ for posterior-derived modes
(Appendix~\ref{app:extended_baselines}).

The rank dependence matches the mode geometry in Section~\ref{sec:coherent_modes}: Mode~1 restores broad positive aggregates, while Modes~2 and~3 supply the dominant covariance for spatial contrasts. With three modes, the compact representation requires approximately $0.626$ MB in float32, compared with $3.48$ MB for the retained $100$-member latent ensemble, a $5.6\times$ reduction. These sizes exclude shared predictive means and metadata. Stationary Mat\'ern baselines are reported in Appendix~\ref{app:covariance}.

\subsection{The effect is already present in a stochastic PDE reference}
\label{sec:advection_results}

For controlled stochastic advection--diffusion, repeated numerical solves allow $R$ to be measured directly from the reference conditional distribution. At $\mathrm{Pe}=80$, the reference exhibits substantial query-dependent amplification, ranging from $R=4.27$ for the central-box average to $10.58$ for east-minus-west. PatchPODiff closely reproduces the same structure, with corresponding ratios ranging from $4.11$ to $10.94$ (Figure~\ref{fig:generality}a). An independent-patch control instead gives mean $R\approx0.992$, confirming that the much larger reference values are not explained by finite-ensemble variation. Full results and controls are reported in Appendix~\ref{app:pde_controls}.

\subsection{A different PDE and architecture recover the same structure}
\label{sec:darcy_results}

\begin{figure}[tbp]
    \centering
    \includegraphics[width=\linewidth]{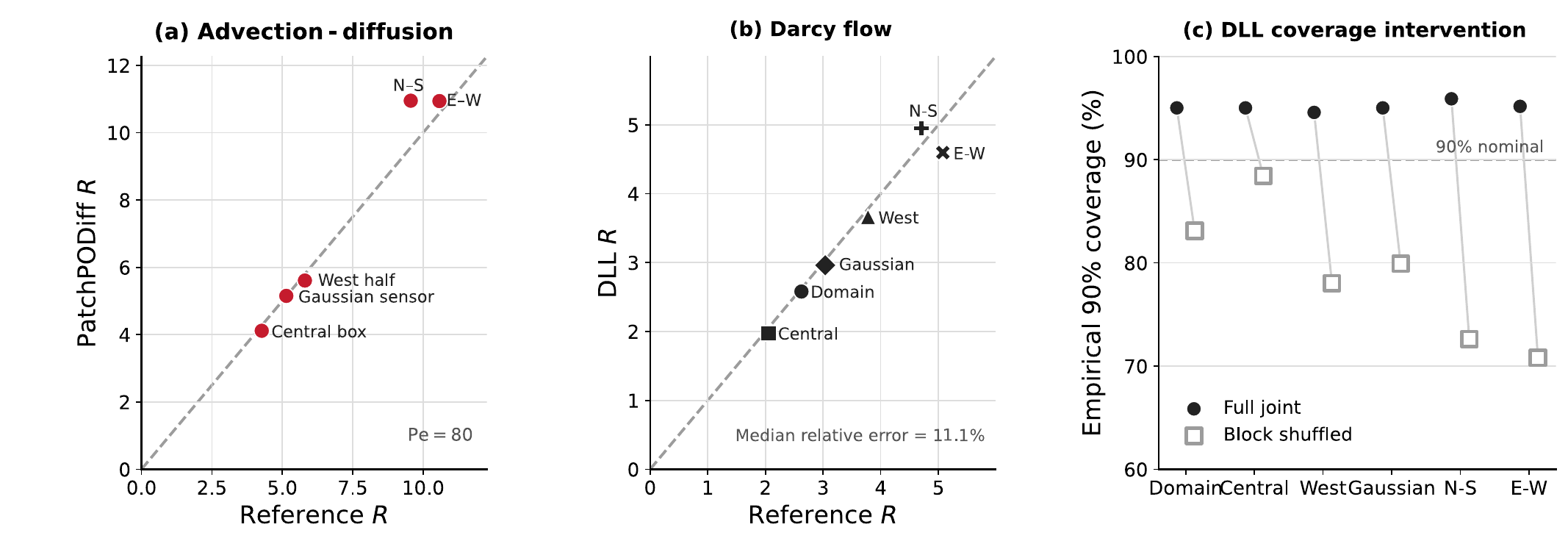}
    \caption{\textbf{Generality across stochastic PDEs and architectures.}
    \textbf{(a)} Advection--diffusion reference versus PatchPODiff $R$ at $\mathrm{Pe}=80$.
    \textbf{(b)} Darcy reference versus DLL $R$.
    \textbf{(c)} DLL nominal-$90\%$ coverage before and after removing cross-block correspondence.}
    \label{fig:generality}
\end{figure}

We next change both the stochastic system and the probabilistic architecture. For stochastic Darcy flow, the empirical PDE reference gives query-dependent ratios ranging from $R=2.06$ to $5.08$, and the independently developed Diffusion Last Layer (DLL) model closely reproduces their ordering and magnitude (Figure~\ref{fig:generality}b), with $11.1\%$ median relative error across test cases and queries. The smaller amplification than in SST and advection--diffusion further indicates that $R$ is a property of the stochastic system and query geometry, rather than an architecture-specific constant.
DLL is mildly overdispersed, which partially cushions the effect on coverage. Nevertheless, removing cross-block correspondence reduces mean nominal-$90\%$ coverage from $95.1\%$ to $78.8\%$ (Figure~\ref{fig:generality}c), including $95.9\%\rightarrow72.6\%$ for north-minus-south and $95.2\%\rightarrow70.8\%$ for east-minus-west. The stronger generality result is therefore the agreement between the reference and learned $R$ structure. Full numerical results and DLL diagnostics are reported in Appendix~\ref{app:dll}. Together, the two PDE experiments show that query-dependent amplification is present in the reference stochastic distributions and recovered by distinct generative architectures.

\subsection{Beyond linear functionals}
\label{sec:nonlinear}

Although Eq.~(3) is specific to linear queries, the practical effect of discarded
dependence also appears for nonlinear quantities. For the fraction of valid ocean
area exceeding a fixed SST-anomaly threshold estimated from 2010, nominal-90\%
coverage on held-out 2011 data drops from $87.1\%$ for the joint ensemble to
$58.4\%$ after independently permuting ensemble identities across patches.
The mean interval width decreases from $0.090$ to $0.056$, while CRPS increases
from $0.0213$ to $0.0341$ ($60.1\%$); the mean prediction remains unchanged at
$0.184$. Thus, the dependence failure is not restricted to linear spatial
functionals.

\section{Discussion and Conclusion}
\label{sec:conclusion}

Local calibration does not determine uncertainty for spatial functionals because aggregation exposes cross-region dependence. The factorization
$R_w=N_{\mathrm{eff}}\kappa$ separates spatial participation from coherence, while mode interventions identify the structures driving the largest errors. Reference-PDE experiments show that this behavior is present in the underlying stochastic distributions and reproduced across distinct generative architectures. When full joint ensembles are impractical, preserving coherent large-scale structure is therefore critical for reliable query-level uncertainty. Our held-out SST experiments show that three
historically estimated modes can recover much
of this query-relevant dependence.

\paragraph{Limitations.}
Our exact decomposition is restricted to linear queries, although the nonlinear
threshold experiment shows that dependence loss extends beyond them. Block
independence is a controlled intervention, the low-dimensional SST mechanism
need not be universal, and the PDE references are finite ensembles. Extending the correction to nonlinear queries
and assessing its transferability across
different spatial systems remain future work.

\subsection*{Reproducibility Statement}

We provide detailed experimental settings in the appendix, including dataset
construction and splits, model architecture and training settings, spatial
partitions, sampling procedures, query definitions, calibration and evaluation
protocols, and additional robustness analyses. The stochastic PDE experiments
likewise include the numerical setup, dataset sizes, model configurations, and
evaluation procedures required to reproduce the reported results. We also
report the relevant random seeds, ensemble sizes, and implementation details
where applicable.

\subsection*{AI Use Statement}

Generative AI tools were used to assist with language polishing, improving clarity and readability, and checking manuscript formatting and presentation. The authors remained responsible for the scientific content, methodology, experiments, analyses, interpretation of results, and final manuscript, and reviewed and verified all AI-assisted edits.

\bibliographystyle{plainnat}
\bibliography{references}

\clearpage
\appendix

\section{Experimental Details}
\label{app:experimental_details}

\subsection{Western Australian SST and PatchPODiff}
\label{app:sst_details}

The primary experiment uses daily sea-surface-temperature anomaly fields over the Western Australian coastal domain on a $640\times480$ ROMS grid. The conditioning input is the coarse ACCESS-S2 SST
field regridded to the ROMS domain, and the prediction
target is the corresponding high-resolution SST anomaly. Land points are masked throughout the analysis and all spatial queries are evaluated only over valid ocean pixels. The anomaly climatology excludes both 2010 and 2011, so neither the calibration nor test targets contribute to the climatological reference.

The structured generative model represents the high-resolution field using non-overlapping $32\times32$ spatial patches arranged on a $20\times15$ grid, giving $P=300$ patches. Each patch is represented by $K=29$ standardized POD coefficients, giving a joint latent dimension of $PK=8700$. The fitted POD artifact retains $99.5\%$ of patchwise training energy. Before operational clipping or other nonlinear post-processing, reconstruction and spatial assembly are affine and can be written as
\begin{equation}
    u=b+Da,
\end{equation}
where $a$ stacks the coefficients from all patches.

The transformer denoiser uses model width 256,
six transformer blocks, eight attention heads,
and a cosine denoising diffusion probabilistic
model (DDPM) schedule with 1000 diffusion steps. Functional uncertainty experiments use $M=100$ independently seeded posterior samples with the 1000-step reverse sampler. The joint generative model samples all patch coefficients together, so cross-patch dependence can be represented even though the spatial representation itself is patchwise.

The model is trained on pre-2010 data. The available 2010 period is reserved for calibration, with 257 days spanning 17 April to 29 December, and 2011 is held out for evaluation, with 363 available days spanning 1 January to 29 December. The global-mode analysis follows a stricter separation: posterior modes are estimated using 2010 only, frozen, and then evaluated on 2011.

For SST covariance quantities, $R_w$, $N_{\mathrm{eff}}$, and $\kappa$ are computed independently for each evaluation day and then aggregated across the test period using the mean. Interval coverage is evaluated day by day.

We use five canonical linear queries. The domain query is a normalized average over all valid ocean points. The north and south queries are normalized means over their fixed regional masks. The north-minus-south query is the difference of these separately normalized regional means, with the analogous construction used for east-minus-west. Thus, the contrast queries have positive and negative weights but remain comparable in physical units to the regional averages.

For each SST evaluation day, $V_{\mathrm{full}}$ and $V_{\mathrm{block}}$
are computed exactly from the sample-space decomposition in Appendix~\ref{app:theory}.
Under a Gaussian approximation, nominal-$90\%$
functional intervals are formed day-wise as
\[
I_{w,t}=
[\mu_{w,t}-1.6449\sqrt{V_{w,t}},
 \mu_{w,t}+1.6449\sqrt{V_{w,t}}].
\]
Here $V_{w,t}$ is the variance from the joint,
block-independent or rank-corrected representation.
Empirical coverage is evaluated across the
363 available test days in 2011.

\subsection{Controlled stochastic advection--diffusion}
\label{app:advection_details}

The controlled experiment uses a two-dimensional stochastic periodic advection--diffusion system for which the conditional solution distribution can be sampled directly. This permits the dependence intervention to be applied to the data-generating distribution itself, independently of any learned model.
The governing equation is
\[
\partial_t u+v\cdot\nabla u=\eta\Delta u,
\]
on a two-dimensional periodic domain, where $v$
is the prescribed advection field and $\eta$
is the diffusivity. Initial conditions are smooth
random Gaussian-blob fields. For each conditional
case, the coarse observed state and PDE regime
are fixed, while repeated reference solves resample
the unresolved stochastic high-resolution realization.
Thus, the reference measures fine-scale uncertainty
conditional on the same coarse information.

High-resolution solution fields are represented on a $128\times128$ grid using $16\times16$ patches. We consider P\'eclet regimes
\[
    \mathrm{Pe}\in\{20,80,320\},
\]
with $\mathrm{Pe}=80$ used for the primary comparison between the reference conditional distribution and PatchPODiff. The data split contains 6000 training cases, 120 calibration cases, and 240 test cases. Patchwise POD representations retain $99.9\%$ of training energy, and learned posterior evaluations use $M=100$ samples.

Five linear queries are evaluated: a central-box average, west-half average, smooth Gaussian-weighted average, north-minus-south contrast, and east-minus-west contrast. The same query definitions are applied to the numerical reference samples and to the learned posterior.

To provide a dependence null, we additionally construct a reference ensemble in which patches are generated independently by construction. In this setting the expected cross-block contribution vanishes, so $R$ should remain close to one up to finite-ensemble variability.

\subsection{Stochastic Darcy flow and Diffusion Last Layer}
\label{app:darcy_details}

The second independent system uses stochastic Darcy flow on a $64\times64$ grid together with Diffusion Last Layer (DLL), a probabilistic operator architecture distinct from PatchPODiff. The spatial output is evaluated using a $4\times4$ block partition.

The governing equation is
$-\nabla\cdot(a\nabla u)=f$ on $(0,1)^2$,
with homogeneous Dirichlet boundary conditions.
The permeability $a$ is a thresholded Gaussian
random field taking values 12 and 3 and is held
fixed as the conditioning input. The forcing is
$f=\lambda\sigma_{\mathrm{ln}}\exp(G_{\mathrm{ln}})
+(1-\lambda)\sigma_{\mathrm{gp}}G_{\mathrm{gp}}$,
where $\lambda=0.1$,
$(\sigma_{\mathrm{ln}},\ell_{\mathrm{ln}})=(10,0.2)$
and $(\sigma_{\mathrm{gp}},\ell_{\mathrm{gp}})=(10,0.5)$.
For each test permeability, the stochastic forcing
fields are resampled to obtain 64 conditional
reference solutions.

The dataset contains 4000 training inputs, 16 validation inputs, and 32 test inputs. For each test input, the empirical conditional PDE reference contains 64 repeated conditional numerical solutions, while DLL produces 100 posterior samples. The random seed is 42. The deterministic operator encoder is trained for 60 epochs and the DLL probabilistic component is trained for a further 60 epochs.

The six downstream queries are the domain mean, central-box average, west-half average, Gaussian-weighted average, north-minus-south contrast, and east-minus-west contrast. Reference and DLL variance ratios are computed using identical query masks and block partitions. We refer to the repeated PDE solutions as an \emph{empirical conditional PDE reference}, rather than an analytic oracle.

\section{Additional Theory and Derivations}
\label{app:theory}

\subsection{Sample-space evaluation without a dense covariance}

Let $A_c\in\mathbb{R}^{M\times PK}$ contain centered
latent samples and let $q=D^\top w$ be the latent
representation of a linear spatial query. The empirical latent covariance is
\[
    \widehat{\Sigma}_a
    =
    \frac{A_c^\top A_c}{M-1}.
\]
Therefore
\begin{equation}
    V_{\mathrm{full}}(w)
    =
    q^\top\widehat{\Sigma}_a q
    =
    \frac{\|A_cq\|_2^2}{M-1}.
    \label{eq:app_full_variance}
\end{equation}
No dense field covariance or latent covariance needs to be explicitly formed.

\subsection{Block decomposition and omitted cross terms}

Partition $A_c$ and $q$ according to the $P$ spatial blocks and define
\[
    v_p=A_{c,p}q_p.
\]
Then
\begin{align}
    V_{\mathrm{full}}
    &=
    \frac{1}{M-1}
    \left\|
        \sum_{p=1}^{P}v_p
    \right\|_2^2,\\
    V_{\mathrm{block}}
    &=
    \frac{1}{M-1}
    \sum_{p=1}^{P}\|v_p\|_2^2.
\end{align}
Expanding the squared norm gives
\begin{equation}
    V_{\mathrm{full}}
    =
    V_{\mathrm{block}}
    +
    \frac{2}{M-1}
    \sum_{p<r}
    \langle v_p,v_r\rangle.
    \label{eq:app_cross_terms}
\end{equation}
Thus, removing cross-block dependence deletes the sample-space inner products between regional contributions. These terms may be positive or negative depending on the query geometry and joint posterior.

The variance ratio can therefore also be written as
\begin{equation}
    R_w
    =
    1+
    \frac{
        2\sum_{p<r}\langle v_p,v_r\rangle
    }{
        \sum_p\|v_p\|_2^2
    }.
    \label{eq:app_R_cross}
\end{equation}
Equation~\ref{eq:app_R_cross} makes explicit why $R_w$ can be either above or below one.

\subsection{Participation--coherence factorization}

Define
\[
    s_p=\frac{\|v_p\|_2}{\sqrt{M-1}}.
\]
The effective participation and coherence are
\begin{equation}
    N_{\mathrm{eff}}
    =
    \frac{(\sum_p s_p)^2}{\sum_p s_p^2},
    \qquad
    \kappa
    =
    \frac{
        \|\sum_pv_p\|_2^2
    }{
        (\sum_p\|v_p\|_2)^2
    }.
\end{equation}
Their product is
\begin{align}
    N_{\mathrm{eff}}\kappa
    &=
    \frac{
        (\sum_p\|v_p\|_2)^2
    }{
        \sum_p\|v_p\|_2^2
    }
    \frac{
        \|\sum_pv_p\|_2^2
    }{
        (\sum_p\|v_p\|_2)^2
    }\\
    &=
    \frac{
        \|\sum_pv_p\|_2^2
    }{
        \sum_p\|v_p\|_2^2
    }
    =
    R_w.
\end{align}
The triangle inequality gives
\[
    \left\|\sum_pv_p\right\|_2
    \leq
    \sum_p\|v_p\|_2,
\]
and therefore
\begin{equation}
    0\leq\kappa\leq1,
    \qquad
    R_w\leq N_{\mathrm{eff}}.
\end{equation}

For a query supported entirely within one block, $N_{\mathrm{eff}}=1$ and the full and block-independent representations coincide, giving $R_w=1$. This serves as an algebraic consistency check for the implementation.

Both $R_w$ and the participation--coherence decomposition are invariant to multiplying $w$ by a non-zero scalar. Consequently, the normalization of a query affects its physical units but not the dependence ratios studied here.

\subsection{Functional importance of predictive covariance modes}

Let the latent covariance admit eigenpairs $(\lambda_j,g_j)$,
\[
\Sigma_a=\sum_j \lambda_j g_j g_j^\top,
\qquad
h_j=Dg_j .
\]
The corresponding field covariance is
\[
\Sigma_u
=
D\Sigma_aD^\top
=
\sum_j \lambda_j h_j h_j^\top .
\]

The fraction of total field variance associated with mode $j$ is
\[
\frac{\lambda_j\|h_j\|_2^2}
{\sum_k \lambda_k\|h_k\|_2^2},
\]
whereas its contribution to the variance of query $w$, with
$q_w=D^\top w$, is
\begin{equation}
\frac{\lambda_j(g_j^\top q_w)^2}
{\sum_k \lambda_k(g_k^\top q_w)^2}.
\label{eq:functional_mode_importance}
\end{equation}

These two quantities need not be similar. A mode containing a modest fraction of field variance
can dominate a downstream functional when it is strongly aligned with that query.

\subsection{Frozen-mode contributions and intervention}
\label{app:mode_details}
Tables~\ref{tab:mode_contributions} and~\ref{tab:mode_removal} report the frozen-mode variance contributions and successive mode-removal ratios used in Figure~\ref{fig:coherent_modes}.
The 2010 covariance is obtained by centering
the 100 posterior samples within each of the
257 calibration days and pooling their
within-day sample covariances:
\[
\widehat{\Sigma}_{2010}
=\frac{1}{257}\sum_{t=1}^{257}
\frac{1}{99}\sum_{m=1}^{100}
(a_t^{(m)}-\bar a_t)
(a_t^{(m)}-\bar a_t)^\top.
\]
Both eigenvectors and eigenvalues are frozen
before evaluation on 2011. Table~\ref{tab:mode_contributions}
reports 2010 modal variance fractions, while
Table~\ref{tab:mode_removal} uses 2011.
\begin{table}[htbp]
\centering
\caption{Fraction of field or functional variance
associated with the first three covariance modes
estimated from within-day-centered 2010 samples.}
\label{tab:mode_contributions}
\begin{tabular}{lccc}
\toprule
Quantity & Mode 1 & Mode 2 & Mode 3 \\
\midrule
Field & 9.99 & 2.63 & 2.01 \\
Domain & 99.70 & 0.19 & 0.00 \\
North & 78.36 & 9.8 & 6.2 \\
South & 69.53 & 15.6 & 9.1 \\
N-S & 1.34 & 55.14 & 33.51 \\
E-W & 0.97 & 53.5 & 31.6 \\
\bottomrule
\end{tabular}
\end{table}

\begin{table}[htbp]
\centering
\caption{Variance ratio after removing successive leading predictive covariance modes.}
\label{tab:mode_removal}
\begin{tabular}{lcccc}
\toprule
Query & Original & Remove 1 & Remove 1--2 & Remove 1--3 \\
\midrule
Domain & 46.65 & 0.14 & 0.058 & 0.057 \\
North  & 23.17 & 6.88 & 3.94 & 1.89 \\
South  & 18.61 & 5.86 & 2.92 & 1.13 \\
N-S    & 8.73 & 10.74 & 4.83 & 1.08 \\
E-W    & 8.16 & 9.73 & 5.34 & 1.47 \\
\bottomrule
\end{tabular}
\end{table}
As a centering sensitivity check, between-day
mean variation accounts for $1.37\%$ of the
uncentered pooled variance. The first three
mode directions from centered and uncentered
constructions have absolute cosines of
$0.993$, $0.989$ and $0.983$. Mode 1's
domain-mean variance share changes from
$99.70\%$ to $99.46\%$, while rank-three
domain recovery changes from $97.7\%$
to $97.6\%$.
\subsection{Positive-semidefinite rank correction}
\label{app:psd_correction}

Let $C_{p,t}$ be the current covariance within
block $p$, and let $L=G_r\Lambda_r^{1/2}$
contain the frozen coherent modes.
Equation~\ref{eq:lowrank_crossblock} corresponds to
\[
\widehat{\Sigma}_{r,t}
=\operatorname{blockdiag}_p
(C_{p,t}-L_pL_p^\top)+LL^\top.
\]
This covariance is positive semidefinite (PSD)
whenever $C_{p,t}-L_pL_p^\top\succeq0$ for
every block. For general block covariances,
we use the PSD-safe construction
\[
\widehat{\Sigma}_{r,t}(\gamma_t)
=\operatorname{blockdiag}_p
(C_{p,t}-\gamma_tL_pL_p^\top)
+\gamma_tLL^\top,
\]
where $\gamma_t$ is the largest value in
$[0,1]$ for which all residual block
covariances are PSD. Such a value always exists
since $\gamma_t=0$ is feasible. This preserves
every within-block covariance exactly.

The unmodified condition holds for all
108,900 SST day--block pairs, with worst
normalized minimum eigenvalue
$1.7\times10^{-3}$. Consequently,
$\gamma_t=1$ throughout and the reported
results are unchanged.
\section{Marginal SST Calibration}
\label{app:marginal_uq}

The functional analysis is performed on a posterior that is reasonably accurate and calibrated at individual locations. Table~\ref{tab:app_marginal} reports reconstruction
and marginal probabilistic metrics, including
mean absolute calibration error (MACE), on the
2011 SST test period.

\begin{table}[htbp]
\centering
\caption{SST reconstruction and marginal uncertainty metrics on 2011. The calibration correction is fitted using 2010 and does not change the predictive mean.}
\label{tab:app_marginal}
\begin{tabular}{lccccc}
\toprule
Method & RMSE & MAE & CRPS & MACE & 90\% cov. \\
\midrule
PatchPODiff & 0.414 & 0.314 & 0.223 & 0.028 & 86.8 \\
PatchPODiff + calibration & 0.414 & 0.314 & 0.223 & 0.018 & 87.7 \\
5-member U-Net ensemble & 0.585 & 0.456 & 0.391 & 0.500 & 32.2 \\
\bottomrule
\end{tabular}
\end{table}

The mild marginal calibration correction improves pointwise coverage while leaving RMSE, MAE, and CRPS unchanged. The severe functional undercoverage observed after removal of cross-block dependence therefore cannot be explained by unusable local predictive uncertainty.

\section{Query Geometry Robustness}
\label{app:query_geometry_robustness}

\subsection{Support-size sweep}
\label{app:support_sweep}

To isolate the effect of spatial support, we construct positive averaging queries over progressively larger collections of patches while preserving their same-sign structure. Table~\ref{tab:support_sweep} summarizes the resulting trend.

\begin{table}[htbp]
\centering
\caption{Functional variance amplification for positive queries with increasing spatial support.}
\label{tab:support_sweep}
\begin{tabular}{lc}
\toprule
Support & $R$ \\
\midrule
Single block & $1$ \\
$3\times3$ patches & approximately $4.0$--$4.9$ \\
$5\times5$ patches & approximately $7.5$--$9.5$ \\
Full domain & $46.65$ \\
\bottomrule
\end{tabular}
\end{table}

Increasing support raises the opportunity for many cross-block contributions to accumulate. The support experiment alone, however, does not explain the difference between broad positive averages and broad sign-changing contrasts, which motivates the coherence analysis.

\subsection{Random smooth queries}
\label{app:random_queries}

We generate 500 smooth random spatial queries from Gaussian-process weight fields over several spatial correlation scales. Half are constrained to be non-negative and therefore behave as smooth spatial aggregates. The remaining half are centered to have zero mean and therefore contain both positive and negative regions. Table~\ref{tab:random_queries} summarizes their dependence geometry.

\begin{table}[htbp]
\centering
\caption{Median participation, coherence and
variance ratio, together with mean nominal-$90\%$
coverage, across 500 smooth random queries.}
\label{tab:random_queries}
\begin{tabular}{lccccc}
\toprule
Family &
$N_{\mathrm{eff}}$ &
$\kappa$ &
$R$ &
Full cov. &
Block cov. \\
\midrule
Positive & 218.8 & 0.1800 & 38.81 & 88.9 & 22.2 \\
Zero-mean & 187.8 & 0.0395 & 7.44 & 91.9 & 55.2 \\
\bottomrule
\end{tabular}
\end{table}

The change in query sign structure has a much larger effect on coherence than on participation. This reproduces the designed-query result without relying on a small hand-selected set of functionals.

\subsection{Recovery on random spatial queries}
\label{app:random_rank_recovery}

We apply the frozen rank-$r$ correction to the
500 random queries from Section~\ref{sec:random_queries}.
For positive aggregates, median variance recovery
is $97.2\%$, $99.4\%$ and $100.1\%$ at ranks
1, 3 and 5, respectively. The corresponding
values for zero-mean contrasts are $13.1\%$,
$98.7\%$ and $99.8\%$. At rank three,
$99.6\%$ of positive queries and $97.6\%$
of contrasts recover between $80\%$ and
$120\%$ of joint variance. Mean nominal-$90\%$
coverages are $88.8\%$ and $91.7\%$,
compared with the original joint benchmarks
of $88.9\%$ and $91.9\%$.

\subsection{Length-scale sweep}
\label{app:lengthscale_sweep}

The same distinction persists as the smoothness scale of the random query is varied. For zero-mean contrast queries, median $R$ increases from approximately $4.0$ at the shortest tested correlation scale to approximately $8.6$ at the largest scale. Larger support therefore increases amplification, but the contrast family remains substantially less coherent than positive queries over the same range. This confirms that spatial scale and sign geometry contribute distinct information.

\subsection{Sensitivity to spatial partition}
\label{app:partition_sensitivity}

\begin{table}[htbp]
\centering
\caption{Domain-mean variance distortion under
different spatial partitions on 2011 SST.
Coverage refers to nominal-$90\%$
block-independent intervals.}
\label{tab:partition_sensitivity}
\small
\begin{tabular}{lcc}
\toprule
Partition & Domain $R$ & Coverage (\%) \\
\midrule
Independent pixels & 9879 & 1.38 \\
300 native patches & 46.65 & 20.4 \\
50 blocks & 18.7 & 32.0 \\
25 blocks & 11.3 & 41.3 \\
12 blocks & 6.8 & 54.0 \\
6 blocks & 3.9 & 65.6 \\
2 blocks & 1.74 & 81.8 \\
\bottomrule
\end{tabular}
\end{table}

For the north--south contrast, the variance
ratio changes from $R=8.73$ under the native
300-patch partition to $R=0.48$ with two blocks.
Thus, removing cross-block dependence can
also overestimate functional variance.

\section{Temporal and Ensemble Robustness}
\label{app:robustness}

\subsection{Moving-block bootstrap}
\label{app:moving_block_bootstrap}

Daily SST errors are temporally correlated, so uncertainty intervals for coverage are computed using a 14-day moving-block bootstrap with 5000 replicates. Each replicate resamples temporal blocks rather than treating individual days as independent.

\begin{table}[htbp]
\centering
\caption{Nominal-90\% coverage and 95\% moving-block-bootstrap intervals for representative SST queries.}
\label{tab:block_bootstrap}
\begin{tabular}{lcc}
\toprule
Query & Joint & Block independent \\
\midrule
Domain &
$89.53$ [$84.02$, $93.94$] &
$20.39$ [$15.43$, $26.73$] \\
E-W &
$95.59$ [$92.83$, $97.80$] &
$52.34$ [$44.63$, $59.78$] \\
\bottomrule
\end{tabular}
\end{table}

The intervals remain well separated. The north, south, and north-minus-south queries show the same qualitative behavior.

\subsection{Season-matched evaluation}
\label{app:season_matched}

To test whether the result is caused by different seasonal composition between calibration and test periods, we repeat the evaluation on a season-matched 257-day subset. The result is nearly unchanged
(Table~\ref{tab:season_matched}).

\begin{table}[htbp]
\centering
\caption{Nominal-90\% coverage in the 257-day season-matched SST evaluation.}
\label{tab:season_matched}
\begin{tabular}{lcc}
\toprule
Query & Joint & Block independent \\
\midrule
Domain & 91.05 & 21.40 \\
North & 94.55 & 35.02 \\
South & 89.49 & 35.02 \\
N-S & 91.05 & 50.58 \\
E-W & 96.89 & 54.86 \\
\bottomrule
\end{tabular}
\end{table}

\subsection{Posterior ensemble size}
\label{app:ensemble_size}

We recompute the SST domain-mean ratio after subsampling the posterior ensemble (Table~\ref{tab:sst_M_sensitivity}).

\begin{table}[htbp]
\centering
\caption{Domain-mean amplification as a function of posterior ensemble size.}
\label{tab:sst_M_sensitivity}
\begin{tabular}{cc}
\toprule
$M$ & Domain $R$ \\
\midrule
25 & 44.41 \\
50 & 45.50 \\
75 & 46.15 \\
100 & 46.65 \\
\bottomrule
\end{tabular}
\end{table}

The headline amplification is already present at $M=25$ and changes only modestly as the ensemble size increases.

\section{Calibration Baselines}
\label{app:calibration}

\subsection{Full five-query comparison}

Table~\ref{tab:app_calibration} gives the complete nominal-90\% coverage comparison used to assess post-hoc calibration strategies. All calibration parameters are fitted using 2010 and frozen before evaluation on 2011.

\begin{table}[htbp]
\centering
\caption{Nominal-90\% functional coverage on 2011.}
\label{tab:app_calibration}
\begin{tabular}{lccccc}
\toprule
Query & Block & Global & Query-spec. & Conformal & Joint \\
\midrule
Domain & 20.4 & 55.4 & 66.7 & 73.6 & 89.5 \\
North  & 32.0 & 75.5 & 79.9 & 85.4 & 90.4 \\
South  & 32.5 & 77.4 & 74.9 & 78.8 & 88.7 \\
N-S    & 45.5 & 90.9 & 82.1 & 82.9 & 88.4 \\
E-W    & 52.3 & 97.8 & 90.4 & 88.2 & 95.6 \\
\bottomrule
\end{tabular}
\end{table}

\subsection{Variance inflation scales}

A single standard-deviation multiplier fitted jointly across all five functionals gives
\[
    s_{\mathrm{global}}=3.257.
\]
The separately fitted 2010 multipliers are listed in Table~\ref{tab:query_scales}.

\begin{table}[htbp]
\centering
\caption{Query-specific standard-deviation multipliers fitted on 2010.}
\label{tab:query_scales}
\begin{tabular}{lc}
\toprule
Query & Scale \\
\midrule
Domain & 4.44 \\
North & 3.52 \\
South & 3.15 \\
N-S & 2.39 \\
E-W & 2.17 \\
\bottomrule
\end{tabular}
\end{table}
For each query $w$, the standard-deviation
multiplier is fitted using the 257 calibration days:
\[
s_w=\inf\left\{s\geq0:
\frac{1}{257}\sum_{i=1}^{257}
\mathbf{1}\left[
|y_{w,i}-\mu_{w,i}|
\leq1.6449s\sqrt{V_{{\rm block},w,i}}
\right]\geq0.9
\right\}.
\]
The global scale uses the pooled five-query
calibration set. All scales are frozen for 2011.
The large variation between queries is expected because each query projects a different subset and sign pattern of the omitted covariance.

\subsection{Cross-query transfer}

To test whether a scale fitted for one query is reusable for another, each of the five query-specific scales is applied to all five evaluation functionals. Table~\ref{tab:cross_transfer} reports rounded 2011 coverage.

\begin{table}[htbp]
\centering
\caption{Cross-query transfer of 2010-fitted scales. Rows identify the query used to fit the scale; columns identify the functional evaluated on 2011. Values are coverage percentages rounded to the nearest percentage point.}
\label{tab:cross_transfer}
\begin{tabular}{lccccc}
\toprule
Scale fitted for & Domain & North & South & N-S & E-W \\
\midrule
Domain & 67 & 88 & 90 & 97 & 100 \\
North  & 59 & 80 & 80 & 93 & 99 \\
South  & 54 & 72 & 75 & 90 & 98 \\
N-S    & 44 & 61 & 62 & 82 & 93 \\
E-W    & 42 & 56 & 58 & 78 & 90 \\
\bottomrule
\end{tabular}
\end{table}

The two most asymmetric transfers are especially informative. The east-minus-west scale gives only $41.6\%$ coverage for the domain mean, while the domain scale gives approximately $99.7\%$ coverage for east-minus-west.

\subsection{Temporal drift}

Calibration also changes across time. The domain-mean scale fitted on 2010 is $4.44$, whereas the diagnostic scale required to attain nominal coverage on 2011 is approximately $7.25$. The correction therefore depends not only on the functional but also on the calibration distribution.

\subsection{Functional conformal calibration}

Functional conformal calibration is performed after projection to the scalar downstream query and separately for each functional using the 2010 calibration period.
The nonconformity score is the absolute query
residual $S_{w,i}=|y_{w,i}-\mu_{w,i}|$.
For $n=257$ and $\alpha=0.1$, the calibrated
radius is the 233rd ordered score, giving
the interval
$[\mu_{w,t}-S_{w,(233)},
\mu_{w,t}+S_{w,(233)}]$.
Unlike variance scaling, the resulting
half-width is constant across days for
each query.
The calibrated scalar interval is then evaluated without refitting on 2011. This improves coverage relative to the raw block representation, but does not reconstruct a reusable joint spatial posterior. A new downstream query requires a new scalar calibration problem.

\subsection{Ensemble copula coupling}

We apply historical-template ensemble copula
reordering (ECC-style) to the block-independent
2011 predictive ensemble using dependence
templates from 2010.
For each 2011 date, we select the nearest available
2010 calendar day. The selected historical template
contains 100 jointly indexed ensemble members.
Within each patch, members are ranked by their
patch-mean SST anomalies, and the current 2011
patch samples are reordered using the historical
ranks. Dates without an exact counterpart in
the 2010 calibration period use the nearest
available template.
Within-block samples and their marginal distributions are unchanged; ECC
only reorders ensemble members to impose the historical rank dependence.
The resulting coupled ensemble is evaluated using the same five functionals
and nominal-$90\%$ coverage calculation as the retained-joint and
block-independent ensembles.
\subsection{Extended recovery comparison}
\label{app:extended_baselines}

We also estimate the leading coherent modes from
observed-minus-predictive-mean residuals on the
257 available days in 2010, represented in the
fixed POD coordinates. This does not require
historical joint posterior samples. The first
three residual-derived modes have absolute
directional cosines of $0.987$, $0.974$ and
$0.963$ with the posterior-derived modes,
with eigenvalue ratios of $0.98$--$1.02$.

Across the five canonical queries, the residual-
and posterior-derived rank-three corrections
have mean absolute coverage gaps of $2.1$ and
$2.3$ percentage points from the joint ensemble,
and interval-score ratios of $1.027$ and $1.018$,
respectively. For comparison, conformal calibration
has a coverage gap of $8.7$ points and a score
ratio of $1.085$, while historical-template
copula reordering has a gap of $16.7$ points
and a score ratio of $1.165$.

\begin{table}[htbp]
\centering
\caption{Extended comparison on the five canonical
SST queries. Coverage gaps are mean absolute
differences from the joint ensemble in percentage
points; interval-score ratios are relative
to the joint ensemble.}
\label{tab:extended_baselines}
\small
\begin{tabular}{lcc}
\toprule
Method & Gap (pp) & Score ratio \\
\midrule
Block independent & 54.0 & 1.620 \\
Stationary Mat\'ern & 25.8 & 1.340 \\
Historical-template ECC & 16.7 & 1.165 \\
Global scale & 13.0 & 1.245 \\
Mat\'ern + common & 12.3 & 1.170 \\
Query-specific scale & 11.7 & 1.095 \\
Functional conformal & 8.7 & 1.085 \\
Rank-3 posterior modes & 2.3 & 1.018 \\
Rank-3 residual EOFs & 2.1 & 1.027 \\
Joint ensemble & 0.0 & 1.000 \\
\bottomrule
\end{tabular}
\end{table}

For a nominal-$90\%$ predictive interval
$[\ell,u]$ and observation $y$, the interval
score is
\[
\mathrm{IS}_{0.1}
=(u-\ell)+20(\ell-y)_+ +20(y-u)_+,
\]
where $(x)_+=\max(x,0)$. Score ratios
are computed relative to the joint ensemble
over the five queries and 2011 test days.

\section{Covariance Baselines}
\label{app:covariance}

\subsection{Stationary Mat\'ern models}

We test whether the discarded dependence can be approximated by a stationary local covariance model. Let $h$ denote spatial separation and $\ell$ a fitted length scale. The two Mat\'ern forms used in the principal diagnostics include
\begin{align}
    \rho_{1/2}(h;\ell)
    &=
    \exp(-h/\ell),\\
    \rho_{3/2}(h;\ell)
    &=
    \left(
        1+\frac{\sqrt{3}h}{\ell}
    \right)
    \exp\left(
        -\frac{\sqrt{3}h}{\ell}
    \right).
\end{align}

The practical residual-fit baseline estimates the correlation scale using 2010 residual structure. The best reported $\nu=1/2$ model recovers only $9.3\%$ of domain-mean variance and gives $42.7\%$ nominal-90\% coverage.

The limitation is visible directly in the posterior correlation. Empirical correlation does not decay to zero over the domain but plateaus near
\[
    \rho(h)\approx0.087
\]
for separations beyond approximately 400 km.

\subsection{Mat\'ern plus a common component}
We augment the stationary correlation with a constant coherent term,
\begin{equation}
    \rho_{\mathrm{CM}}(h)
    =
    c+
    (1-c)\rho_{\nu}(h;\ell).
    \label{eq:common_mode_corr}
\end{equation}
The constant term represents a domain-wide component that remains correlated at long distance.

\begin{table}[htbp]
\centering
\caption{Representative domain-mean covariance-recovery diagnostics.}
\label{tab:matern_recovery}
\begin{tabular}{lccc}
\toprule
Fit & $\nu$ & Domain variance recovery & Coverage \\
\midrule
Practical residual Mat\'ern & $1/2$ & 9.3\% & 42.7\% \\
Practical residual Mat\'ern + common & $1/2$ & 61.3\% & 74.9\% \\
Posterior-informed Mat\'ern & $3/2$ & 13.8\% & -- \\
Posterior-informed Mat\'ern + common & $3/2$ & 94.2\% & 84.85\% \\
\bottomrule
\end{tabular}
\end{table}

The posterior-informed common component recovers
$94.2\%$ of domain-mean variance, compared with
$61.3\%$ for the practical residual-based fit.
However, the common component does not improve
recovery uniformly across query geometries. Recovery for the two sign-changing contrasts decreases when the same global component is added. Representative recovery results are reported in Table~\ref{tab:matern_recovery}. This is consistent with the mode analysis: a same-sign coherent component aligns strongly with broad positive averages but not with all possible query geometries.

These results motivate the approximation
\begin{equation}
\Sigma_u
\approx
\Sigma_{\mathrm{local}}
+
\sum_{j=1}^{r}\lambda_j h_j h_j^\top,
\qquad
h_j=Dg_j .
\end{equation}
Here $\Sigma_{\mathrm{local}}$ denotes the
residual local covariance after accounting
for the within-block contributions of the
retained coherent modes.
The rank-three correction is evaluated in
Section~\ref{sec:lowrank_correction}, while
selecting the optimal rank and basis across
different systems remains an open question.

\section{Controlled PDE Checks}
\label{app:pde_controls}

\subsection{P\'eclet-number sweep}
\label{app:pe_sweep}

The dependence intervention is evaluated directly on reference conditional distributions at
\[
    \mathrm{Pe}\in\{20,80,320\}.
\]
Across all five queries and three regimes, reference full-to-block variance ratios range from approximately $4.27$ to $11.82$. Averaged across the 15 query--regime combinations, nominal-90\% coverage is approximately $89.8\%$ under the full reference dependence and $46.7\%$ under block independence.

At $\mathrm{Pe}=80$, the learned posterior reproduces the reference query structure closely (Table~\ref{tab:pe80_R}):

\begin{table}[htbp]
\centering
\caption{Reference and learned functional variance ratios at $\mathrm{Pe}=80$.}
\label{tab:pe80_R}
\begin{tabular}{lcc}
\toprule
Query & PDE reference $R$ & PatchPODiff $R$ \\
\midrule
Central box & 4.27 & 4.11 \\
Gaussian & 5.14 & 5.15 \\
West half & 5.80 & 5.61 \\
N-S & 9.56 & 10.95 \\
E-W & 10.58 & 10.94 \\
\bottomrule
\end{tabular}
\end{table}

For example, the east-minus-west reference query has $R=10.58$, with approximately $88.9\%$ full coverage and $38.4\%$ block-independent coverage.

\subsection{Independent-patch null}
\label{app:pde_null}

The independent-patch reference is constructed so that no cross-block dependence exists in the data-generating distribution. Across the stored finite ensembles, the mean ratio is
\[
    \overline{R}=0.992,
\]
with observed values spanning approximately $0.90$--$1.12$.

This range is used only as an empirical indication of finite-ensemble variability under genuine independence. It is not interpreted as a formal confidence interval or universal noise floor.

\subsection{PDE ensemble-size sensitivity}
\label{app:pde_M}
The learned PDE ratios are stable under posterior subsampling (Table~\ref{tab:pde_M}).

\begin{table}[htbp]
\centering
\caption{PDE variance-ratio sensitivity to posterior ensemble size.}
\label{tab:pde_M}
\begin{tabular}{ccc}
\toprule
$M$ & E-W $R$ & N-S $R$ \\
\midrule
25  & 10.69 & 10.83 \\
50  & 10.83 & 10.93 \\
75  & 10.87 & 10.95 \\
100 & 10.94 & 10.95 \\
\bottomrule
\end{tabular}
\end{table}

The changes from $M=25$ to $M=100$ are small relative to the magnitude of the effect.

\subsection{POD compression across P\'eclet regimes}
The POD rank required to retain $99.9\%$ patchwise energy increases as the system becomes more advection dominated (Table~\ref{tab:pde_pod_rank}).
\begin{table}[htbp]
\centering
\caption{Patchwise POD rank and approximate compression across P\'eclet regimes.}
\label{tab:pde_pod_rank}
\begin{tabular}{ccc}
\toprule
$\mathrm{Pe}$ & $K$ & Approx. compression \\
\midrule
20 & 6 & $42.7\times$ \\
80 & 9 & $28.4\times$ \\
320 & 16 & $16.0\times$ \\
\bottomrule
\end{tabular}
\end{table}

\section{Darcy and DLL Verification}
\label{app:dll}

\subsection{Reference versus DLL variance ratios}

Table~\ref{tab:dll_R} reports the complete comparison between the empirical conditional PDE reference and DLL.

\begin{table}[htbp]
\centering
\caption{Median functional variance ratios for stochastic Darcy flow.}
\label{tab:dll_R}
\begin{tabular}{lcc}
\toprule
Query & PDE reference & DLL \\
\midrule
Domain & 2.625 & 2.580 \\
Central box & 2.058 & 1.973 \\
West half & 3.779 & 3.665 \\
Gaussian & 3.037 & 2.961 \\
N-S & 4.707 & 4.948 \\
E-W & 5.078 & 4.597 \\
\bottomrule
\end{tabular}
\end{table}

Across individual test-case/query pairs, the median absolute relative error in $R$ is $11.10\%$.

\subsection{Spread and coverage diagnostics}
DLL is somewhat overdispersed relative to the empirical conditional PDE reference. The global DLL-to-reference spread ratio is
\[
    1.23946.
\]
This overdispersion raises raw nominal-$90\%$ coverage and therefore partially cushions the coverage loss caused by removing cross-block dependence (Table~\ref{tab:dll_coverage}).

\begin{table}[htbp]
\centering
\caption{Selected DLL nominal-90\% functional coverage before and after removing cross-block dependence.}
\label{tab:dll_coverage}
\begin{tabular}{lcc}
\toprule
Query & Full DLL & Block independent \\
\midrule
Mean across queries & 95.12 & 78.82 \\
Domain & 95.10 & 78.80 \\
N-S & 95.90 & 72.61 \\
E-W & 95.17 & 70.80 \\
\bottomrule
\end{tabular}
\end{table}

The absolute coverage drop should therefore be interpreted conservatively. The stronger evidence for architecture independence is the close match between the reference and DLL query-dependent $R$ structure.

\clearpage
\subsection{Training and sampling configuration}
The verified Darcy and DLL configuration is summarized in Table~\ref{tab:dll_config}.
\begin{table}[htbp]
\centering
\caption{Verified stochastic-Darcy and DLL configuration.}
\label{tab:dll_config}
\begin{tabular}{lc}
\toprule
Setting & Value \\
\midrule
Spatial grid & $64\times64$ \\
Spatial partition & $4\times4$ blocks \\
Training inputs & 4000 \\
Validation inputs & 16 \\
Test inputs & 32 \\
PDE reference draws per test input & 64 \\
DLL samples per test input & 100 \\
Random seed & 42 \\
Operator encoder training & 60 epochs \\
DLL training & 60 epochs \\
\bottomrule
\end{tabular}
\end{table}

\section{Repeated Query Timing}
\label{app:query_timing}

For an affine decoder, a linear functional can be evaluated directly from the retained latent sample factor after computing the projected query $q=D^\top w$. We benchmark this latent-space evaluation against querying a cached high-resolution ensemble and against decoding all high-resolution posterior members before evaluating the query.

Each timing configuration uses 25 warm-up iterations followed by 120 timed repetitions. The $Q=1$ configuration is excluded from headline comparisons because the timing artifact flags this regime as a small-kernel launch anomaly and the strict monotonicity sanity check does not pass at that point.

\begin{table}[htbp]
\centering
\caption{Corrected post-hoc functional-query benchmark.}
\label{tab:query_timing}
\begin{tabular}{rcccc}
\toprule
$Q$ &
Latent &
Cached HR &
Decode + query &
Speedup \\
\midrule
10 &
0.081 ms &
0.335 ms &
1.365 ms &
$16.86\times$ \\
100 &
0.083 ms &
1.128 ms &
2.164 ms &
$26.14\times$ \\
1000 &
0.154 ms &
8.264 ms &
9.313 ms &
$60.40\times$ \\
\bottomrule
\end{tabular}
\end{table}
For $Q=10$--$1000$, direct latent-space evaluation is approximately $16.9$--$60.4\times$ faster than decode-and-query evaluation (Table~\ref{tab:query_timing}). The benchmark concerns repeated post-hoc evaluation once the structured posterior has already been generated; it does not include model training or posterior sampling time.

\end{document}